\documentclass[letterpaper,10pt,conference]{ieeeconf}
\IEEEoverridecommandlockouts
\useRomanappendicesfalse

\usepackage[T1]{fontenc}
\usepackage{times,mathptmx}
\usepackage[table]{xcolor}
\usepackage{amsmath,amssymb}
\usepackage{graphicx}
\usepackage{booktabs,multirow,makecell,tabularx}
\usepackage{stfloats}

\makeatletter
\newenvironment{inlinetable}{\par\addvspace{3pt}\noindent\begin{minipage}{\linewidth}\def\@captype{table}\setlength{\abovecaptionskip}{3pt}}{\end{minipage}\par\addvspace{3pt}}
\newenvironment{inlinefigure}{\par\addvspace{5pt}\noindent\begin{minipage}{\linewidth}\def\@captype{figure}}{\end{minipage}\par\addvspace{5pt}}
\makeatother
\usepackage{titletoc}

\titlecontents{section}[1.5em]{\small\addvspace{0.35em}}{\contentslabel{1.5em}}{}{\titlerule*[0.5pc]{.}\contentspage}
\titlecontents{subsection}[3.3em]{\small}{\contentslabel{2.4em}}{}{\titlerule*[0.5pc]{.}\contentspage}
\usepackage{cite,url}
\usepackage[hidelinks]{hyperref}

\definecolor{shortcolor}{HTML}{fbe5d6}
\definecolor{medcolor}{HTML}{f0f8f1}
\definecolor{longcolor}{HTML}{dae3f3}
\definecolor{avgcolor}{HTML}{E7E6E6}
\providecommand{\methodname}{\textsc{DAWN}}
\renewcommand{\keywords}[1]{\par\smallskip\noindent{\small\textbf{Keywords: }#1}\par}

\title{\LARGE\bf Worlds Teach, Actions Execute: Decoupled World-to-Action Distillation for Robot Manipulation}
\author{Yajie Li$^{1,*}$, Bozhou Zhang$^{1,*}$, Chun Gu$^{1,2}$, Xiaofei Wei$^{1,2}$,\\
Nan Song$^{1}$, Xiatian Zhu$^{3}$, Li Zhang$^{1,2,\dagger}$\\[0.5em]
{\small\url{https://logosintelligencelab.github.io/DAWN/}}\thanks{$^{*}$Equal contribution. $^{\dagger}$Corresponding author.}\thanks{$^{1}$School of Data Science, Fudan University.}\thanks{$^{2}$Shanghai Innovation Institute.}\thanks{$^{3}$University of Surrey.}}

\ifdefined\pdfminorversion
\else
  
\fi

\begin{document}
\raggedbottom
\maketitle
\thispagestyle{empty}
\pagestyle{empty}

\begin{abstract}
    World action models improve robot control by learning to predict future scenes alongside robot actions. However, running a large video model during control is costly. Recent methods reduce or skip video generation, but still need to run the video backbone at deployment.
    We introduce \textbf{\methodname{}} (\textbf{D}ecoupled \textbf{A}ction from \textbf{W}orld k\textbf{N}owledge), which uses a world model only as a training-time teacher and deploys a standalone action model.
    However, the teacher's future-scene features encode both object and gripper motion and visual appearance, such as background textures.
    Direct feature matching can therefore divert the action model's capacity toward visual details irrelevant to control.
    We address this by introducing an auxiliary image-generation branch to model appearance.
    During training, this branch and the action model jointly reconstruct the teacher's future-scene features, encouraging the action model to focus on changes relevant to manipulation.
    After training, both the world model and the auxiliary branch are dropped; the action model predicts actions directly from current observations and language instructions.
    Experiments on LIBERO, LIBERO-Plus, RoboTwin~2.0, and six real-world tasks demonstrate competitive manipulation performance.
    In our RTX~4090 comparison, \methodname{} reduces the reported inference latency from 148.5 to 79.6\,ms (a 46.4\% reduction) in comparison to a variant that always runs the world model, while achieving similar benchmark success rates.
\end{abstract}

\section{Introduction}
\begin{figure*}[t]
\centering
\includegraphics[width=\linewidth]{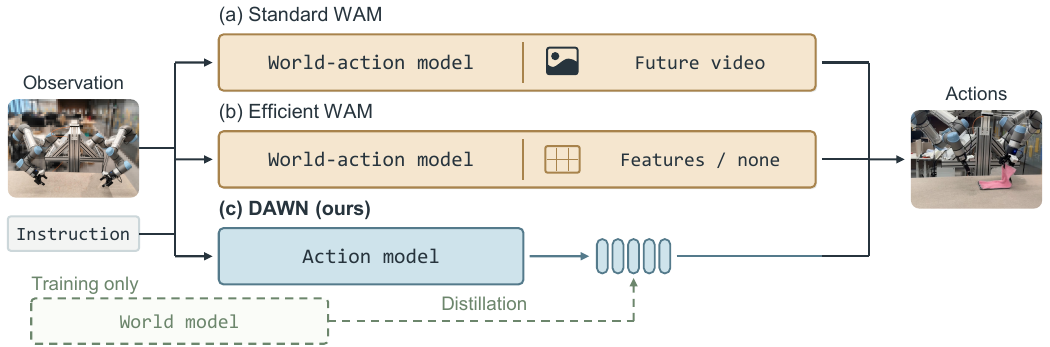}
\caption{\textbf{World Action Model inference paradigms.} (a)~Standard WAMs synthesize explicit future video at inference, providing spatiotemporal context but incurring substantial cost from iterative denoising. (b)~Efficient WAMs eliminate full video generation by repurposing the backbone as a feature encoder or compressing denoising, yet still retain auxiliary world-model components at inference. (c)~\textit{Ours}: the world model serves solely as a training-time teacher, distilling action-centric structural priors into the action model via dynamics-appearance disentangled distillation; at inference, only the standalone action model operates with no generative overhead.}
\label{fig:teaser}
\end{figure*}
Robotic manipulation requires grounding visual observations and language instructions into executable actions, motivating Vision-Language-Action (VLA) models~\cite{rt2,openvla,pi0}. While benefiting from large-scale vision-language pretraining, their reliance on static image-text data limits exposure to temporal dynamics governing physical interaction. World Action Models (WAMs)~\cite{pred_action,unified_vam,unified_wm} enrich policy learning with spatiotemporal foresight by jointly predicting future visual states and actions, inheriting rich priors from video foundation models~\cite{unleashing_video,gr2} and leveraging video prediction as visual planning~\cite{unipi,video_lang_plan}.

Existing WAMs follow two paradigms: cascaded architectures~\cite{gr2,videovla}, where a world branch synthesizes a visual plan before a separate action branch decodes commands; and joint architectures~\cite{pred_action,unified_vam,unified_wm} that unify future state prediction and action generation. Both typically couple video prediction with action generation at inference, and iterative denoising for video synthesis introduces considerable computational overhead, challenging real-time closed-loop control.

Recent work makes progress toward reconciling WAM effectiveness with inference efficiency. Fast-WAM~\cite{fast_wam} retains video co-training while removing explicit future generation at inference, repurposing the video backbone as a single-pass encoder. However, it still relies on the video backbone to encode observations for action prediction at inference. S-VAM~\cite{svam} compresses multi-step video denoising into single-step inference via self-distillation, yet still uses the video backbone and feature decouplers at inference. These observations suggest an ideal solution should enable the action model to inherit the world model's future-predictive knowledge while operating independently at inference.

As illustrated in Figure~\ref{fig:teaser}, we advocate a different perspective: the world model and action model should assume entirely \emph{asymmetric} roles---the world model \emph{teaches} during training by providing structured future dynamics as a supervisory signal, while the action model independently \emph{executes} at inference without generative overhead. This motivates three desiderata: \textbf{(i)~Fast}---no video prediction or auxiliary processing at inference; \textbf{(ii)~Informed}---the action model should encode future transition dynamics captured by the world model; and \textbf{(iii)~Focused}---representations should prioritize action-relevant dynamics over visual appearance details.

A natural approach is to distill the world model's intermediate features into the action model via forward dynamics prediction. However, these features deeply entangle visual appearance---textures, lighting, backgrounds---with action-relevant dynamics---object displacements, gripper movements, contact changes. Aligning to such entangled features forces the action model to expend capacity on appearance information irrelevant for control, diluting the action-predictive signal.

Building on this, we introduce \textbf{\methodname{}} (\textbf{D}ecoupled \textbf{A}ction from \textbf{W}orld k\textbf{N}owledge), a framework connecting a dedicated world model and an action model through \textbf{dynamics-appearance disentangled distillation}. An auxiliary appearance generation pathway absorbs visual appearance from the world model's future features, encouraging the action model to specialize in action-relevant dynamics critical for manipulation. During training, the frozen world model transfers \emph{action-centric structural priors}; at inference, the world model and distillation module are discarded, and only the action model operates. Experiments demonstrate that \methodname{} achieves performance comparable to WAM-based approaches while eliminating inference-time video generation cost.

Our contributions are summarized as follows:
\begin{itemize}
    \item We identify the tension in World Action Models between inference efficiency and future-informed action prediction, and propose a training-inference asymmetric paradigm where the world model teaches during training and only the action model executes at inference.
    \item We introduce dynamics-appearance disentangled distillation, leveraging complementary learning with an auxiliary appearance pathway to encourage the action model to internalize action-relevant dynamics while filtering out irrelevant visual appearance.
    \item Experiments on LIBERO, LIBERO-Plus, RoboTwin~2.0, and real-world tasks demonstrate that \methodname{} achieves WAM-level performance with only the action model at inference, eliminating the computational overhead of video generation.
\end{itemize}

\noindent A comprehensive review of related work is provided in Appendix~\ref{app:related_work}.
\section{Method}

\begin{figure*}[t]
\centering
\includegraphics[width=\linewidth]{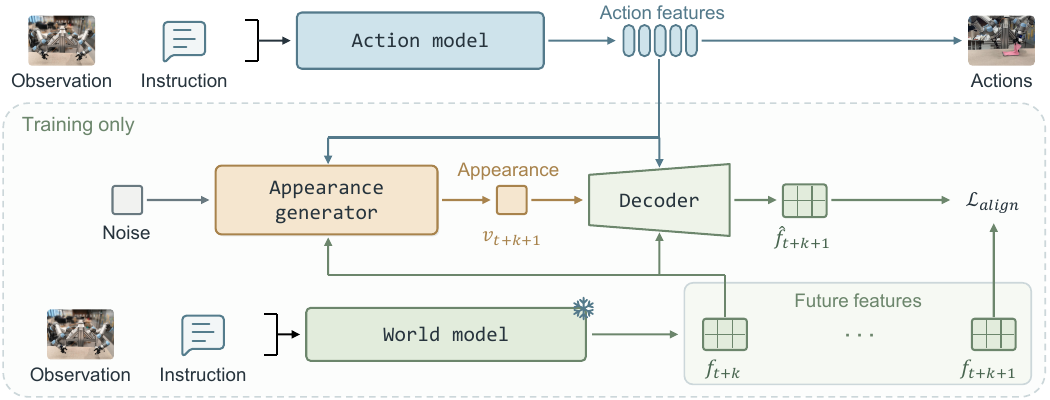}
\caption{\textbf{Overview of \methodname{}.} During training, a frozen world model generates future structural features from the current observation and language instruction. The dynamics-appearance disentangled distillation module separates action-relevant dynamics from visual appearance: an auxiliary appearance generator absorbs appearance information, while the action model's representations are driven to encode the complementary dynamics. Blue connections carry action features, while green connections show teacher conditioning and feature alignment. At inference, the world model and distillation module are discarded; only the action model operates.}
\label{fig:overview}
\end{figure*}

\subsection{Problem Formulation and Overview}

\paragraph{Task Paradigm}

Given a visual observation $o_t$ and a language instruction $l$, the goal is to predict an action sequence $a_{t:t+H-1}$ over an action horizon $H$. Robot manipulation tasks are challenging because the policy must ground high-level language goals in the current scene, identify task-relevant objects and spatial relations, and produce temporally coherent low-level controls under contact-rich interactions, occlusions, and changing object states.

\paragraph{Framework Overview}

\methodname{} addresses this challenge through a training-inference asymmetry with three components, illustrated in Figure~\ref{fig:overview}:

\noindent(1)~A \emph{frozen world model}---built on the LTX-Video~\cite{ltxvideo} video diffusion transformer, pretrained on large-scale video data and adapted to multi-view robot observations, with parameters $\phi$ frozen after adaptation. Given $o_t$ and $l$, it generates $K$ future frames and provides intermediate layer features $\mathbf{f}_{t+1:t+K}$ as structural priors.

\noindent(2)~A \emph{dynamics-appearance disentangled distillation module} that selectively transfers action-centric priors from these features.

\noindent(3)~An \emph{action model} that predicts control commands independently of the video generation model. Since the world model is completely removed at inference time, the action model cannot rely on world-model features as inputs; it must encode the raw observation and instruction on its own while absorbing the structural priors provided during training. We therefore instantiate the model with the Qwen3-VL~\cite{bai2025qwen3} vision-language backbone, whose strong capacity supports standalone vision-language understanding and the distillation of future-scene priors, and attach a lightweight MLP-based action head to predict $\hat{a}_{t:t+H-1}$.

\noindent During training, all three components interact; at inference, only the action model operates:
\begin{equation}
    p_\theta(a_{t:t+H-1} \mid o_t, l) = p_\theta(a_{t:t+H-1} \mid \mathbf{z}_a(o_t, l)),
\end{equation}
where $\mathbf{z}_a$ denotes the action-predictive embedding produced from the current observation and language instruction, enriched during training with distilled action-centric structural priors.

\subsection{Dynamics-Appearance Disentangled Distillation}

\begin{figure}[t]
\centering
\includegraphics[width=\linewidth]{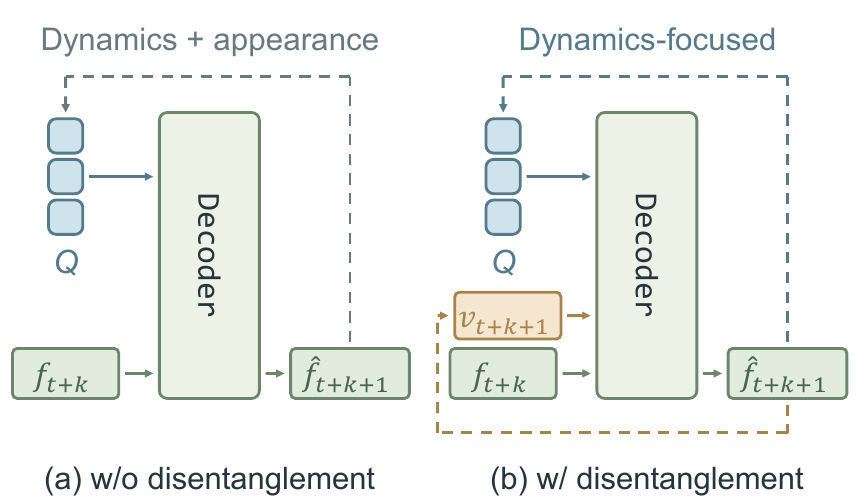}
\caption{\textbf{Dynamics-appearance disentangled distillation.} Blue tokens are action features $Q$; the yellow box is the appearance representation $v_{t+k+1}$ from Figure~\ref{fig:overview}. Solid arrows show decoder inputs and reconstruction. Dashed arrows indicate schematic learning pressure, not separate losses: (a)~entangled supervision of dynamics and appearance; (b)~appearance modeling through $v_{t+k+1}$ encourages $Q$ to focus on dynamics.}
\label{fig:disentangle}
\end{figure}

The future features $\mathbf{f}_{t+1:t+K}$ entangle \textit{action-relevant dynamics} (object displacements, gripper changes, contacts) with \textit{visual appearance} (textures, lighting, backgrounds). Direct alignment to such entangled features wastes action representation capacity on control-irrelevant appearance. To address this, as illustrated in Figure~\ref{fig:disentangle}, we introduce an auxiliary appearance generation pathway built upon InstructPix2Pix~\cite{instructpix2pix}, a conditional image editing diffusion model fine-tuned with LoRA~\cite{lora}. Its pretrained image-to-image generation capacity naturally fits modeling frame-to-frame appearance transitions, supporting the separation of dynamics from appearance.

The world model's future features are organized into adjacent frame transition pairs following a forward dynamics formulation, modeling $\mathbf{f}_{t+k} \rightarrow \mathbf{f}_{t+k+1}$. The source frame features are projected into a compact latent space as the image condition, while the action model's intermediate representations $Q$ are projected into the editing model's conditioning space via a learnable projector. The editing model generates visual appearance information for the future frame:
\begin{equation}
    v_{t+k+1} = \mathcal{E}(\mathrm{Proj}_{\mathrm{img}}(\mathbf{f}_{t+k}),\; \mathrm{Proj}_{\mathrm{act}}(Q)),
\end{equation}
where $\mathcal{E}$ is the pretrained editing model, $\mathrm{Proj}_{\mathrm{img}}$ projects source features into latent space, and $\mathrm{Proj}_{\mathrm{act}}$ maps action representations into the conditioning space. A decoder then reconstructs the next-frame structural features jointly conditioned on the source features, generated appearance, and action embeddings:
\begin{equation}
    \hat{\mathbf{f}}_{t+k+1} = \mathrm{Decode}(\mathbf{f}_{t+k},\; v_{t+k+1},\; Q).
\end{equation}
Since the pretrained editing model inherently handles visual appearance, the action embeddings are driven to encode the complementary residual---action-relevant dynamics. This encourages the action representations to specialize in task-relevant dynamics while the auxiliary pathway absorbs appearance.

\subsection{Training and Inference}

\textbf{Stage~1: World Model Preparation.} The world model is pretrained and fine-tuned as described above, after which the parameters $\phi$ are frozen. Full training data composition is provided in Appendix~\ref{subsec:training_data_config}.

\textbf{Stage~2: Distillation and Action Model Training.} The distillation module and the action model are trained end-to-end with the frozen world model providing structural supervision. The total training objective $\mathcal{L} = \mathcal{L}_{\mathrm{act}} + \lambda \mathcal{L}_{\mathrm{align}}$ combines a \textit{structural prior alignment loss} $\mathcal{L}_{\mathrm{align}}$ that aligns the reconstructed features with the world model's future structural features, and an \textit{action prediction loss} $\mathcal{L}_{\mathrm{act}}$ that supervises the final action output, where $\lambda$ is a balancing coefficient.

\textbf{Inference.} The world model and distillation module are discarded. Only the action model runs:
\begin{equation}
    a_{t:t+H-1} = \mathrm{ActionModel}(o_t, l).
\end{equation}
This eliminates the need for video generation at inference while retaining the action-centric structural priors distilled during training.
\section{Experiments}
\setlength{\textfloatsep}{6pt plus 1pt minus 1pt}

\begin{table}[t]
\caption{\textbf{Evaluation results on the LIBERO benchmark.} We report the task success rate (\%) for each suite and the average across all tasks. Each task is evaluated over 50 episodes (500 episodes per suite).}
\label{tab:libero}
\centering
\fontsize{9}{10.5}\selectfont
\setlength{\tabcolsep}{1.5pt}
\begin{tabularx}{\linewidth}{l*{5}{>{\centering\arraybackslash}X}}
\toprule
\multirow{2}{*}{Method} & \multicolumn{5}{c}{LIBERO} \\
\cmidrule(lr){2-6}
& Spatial & Object & Goal & Long & \cellcolor{avgcolor}Avg \\
\midrule
LAPA~\cite{lapa} & 73.8 & 74.6 & 58.8 & 55.4 & \cellcolor{avgcolor}65.7 \\
UniVLA~\cite{unified_vla_model} & 96.5 & 96.8 & 95.6 & 92.0 & \cellcolor{avgcolor}95.2 \\
OpenVLA-OFT~\cite{openvla,finetuning_vla} & 97.6 & 98.4 & 97.9 & 94.5 & \cellcolor{avgcolor}97.1 \\
$\pi_0$~\cite{pi0} & 96.8 & 98.8 & 95.8 & 85.2 & \cellcolor{avgcolor}94.2 \\
$\pi_0$\texttt{-Fast}~\cite{fast_tokenizer} & 96.4 & 96.8 & 88.6 & 60.2 & \cellcolor{avgcolor}85.5 \\
WorldVLA~\cite{worldvla} & 87.6 & 96.2 & 83.4 & 60.0 & \cellcolor{avgcolor}81.8 \\
villa-X~\cite{villax} & 97.5 & 97.0 & 91.5 & 74.5 & \cellcolor{avgcolor}90.1 \\
GR00T N1~\cite{groot_n1} & 94.4 & 97.6 & 93.0 & 90.6 & \cellcolor{avgcolor}93.9 \\
$\pi_{0.5}$~\cite{pi05} & 98.8 & 98.2 & 98.0 & 92.4 & \cellcolor{avgcolor}96.9 \\
\midrule
\methodname{} & 96.2 & 100.0 & 98.2 & 94.2 & \cellcolor{avgcolor}97.2 \\
\hspace*{0.5cm} w/ WM Infer. & 96.5 & 99.7 & 98.7 & 94.1 & \cellcolor{avgcolor}97.3 \\
\hspace*{0.5cm} w/o WM Distill & 96.0 & 99.4 & 97.4 & 93.6 & \cellcolor{avgcolor}96.6 \\
\bottomrule
\end{tabularx}
\end{table}
\begin{table*}[b]

\caption{\textbf{Evaluation results on the LIBERO-Plus benchmark.} We report the average success rate (\%) across each perturbation dimension, where each perturbation includes the four task suites from the original LIBERO benchmark. Avg denotes the average score over all tasks.}
\label{tab:libero_plus}
\centering
\fontsize{9}{10.5}\selectfont
\setlength{\tabcolsep}{3.25pt}
\begin{tabularx}{\linewidth}{l*{8}{>{\centering\arraybackslash}X}}
\toprule
\multirow{2}{*}{Method} & \multicolumn{8}{c}{LIBERO-Plus} \\
\cmidrule(lr){2-9}
& Camera & Robot & Language & Light & Background & Noise & Layout & \cellcolor{avgcolor}Avg \\
\midrule
UniVLA~\cite{unified_vla_model} & 1.8 & 46.2 & 69.6 & 69.0 & 81.0 & 21.2 & 31.9 & \cellcolor{avgcolor}42.9 \\
OpenVLA-OFT~\cite{openvla,finetuning_vla} & 56.4 & 31.9 & 79.5 & 88.7 & 93.3 & 75.8 & 74.2 & \cellcolor{avgcolor}69.6 \\
$\pi_0$~\cite{pi0} & 13.8 & 6.0 & 58.8 & 85.0 & 81.4 & 79.0 & 68.9 & \cellcolor{avgcolor}53.6 \\
$\pi_0$\texttt{-Fast}~\cite{fast_tokenizer} & 65.1 & 21.6 & 61.0 & 73.2 & 73.2 & 74.4 & 68.8 & \cellcolor{avgcolor}61.6 \\
WorldVLA~\cite{worldvla} & 0.1 & 27.9 & 41.6 & 43.7 & 17.1 & 10.9 & 38.0 & \cellcolor{avgcolor}25.0 \\
Fast-WAM~\cite{fast_wam} & 15.9 & 42.8 & 66.6 & 77.8 & 51.0 & 37.4 & 59.0 & \cellcolor{avgcolor}48.6 \\
\midrule
\methodname{} & 53.0 & 68.4 & 88.2 & 96.5 & 97.1 & 76.3 & 82.4 & \cellcolor{avgcolor}78.7 \\
\hspace*{0.5cm} w/ WM Infer. & 50.2 & 70.4 & 86.3 & 95.9 & 97.9 & 76.1 & 84.5 & \cellcolor{avgcolor}78.5 \\
\hspace*{0.5cm} w/o WM Distill & 42.9 & 62.9 & 84.9 & 96.3 & 96.1 & 74.7 & 83.0 & \cellcolor{avgcolor}75.4 \\
\bottomrule
\end{tabularx}

\end{table*}

\subsection{Implementation Details}

\textbf{World model.}
The frozen world model is built on a 2B-parameter video DiT backbone (LTX-Video~\cite{ltxvideo}) adapted to multi-view robot observations, providing intermediate structural features as distillation targets. Details are in Appendix~\ref{app:world_model}.

\textbf{Appearance generation pathway.}
The auxiliary appearance branch uses InstructPix2Pix~\cite{instructpix2pix}, a conditional latent diffusion model fine-tuned with LoRA~\cite{lora}. It models the appearance content of the world model's future features, encouraging the action branch to specialize in dynamics through complementary learning.

\textbf{Action prediction module.}
A Qwen3-VL~\cite{bai2025qwen3} backbone with a lightweight MLP action head independently encodes observations and instructions at deployment, as the world model and distillation module are discarded. Details are in Appendix~\ref{app:training}.

\begin{table*}[t]

\caption{\textbf{Evaluation results on RoboTwin~2.0.} We report the task success rate (\%) under the clean setting. All policies are jointly trained across all 10 tasks. Background colors indicate horizon category: \colorbox{shortcolor}{short ($\leq$\,400)}, \colorbox{medcolor}{medium (400--800)}, and \colorbox{longcolor}{long ($\geq$\,800)} steps.}
\label{tab:robotwin}
\centering
\fontsize{9}{10.5}\selectfont
\setlength{\tabcolsep}{5pt}
\begin{tabularx}{\linewidth}{l|*{5}{>{\centering\arraybackslash}X}|*{3}{>{\centering\arraybackslash}X}}
\toprule
Task & DP~\cite{diffusion_policy} & ACT~\cite{act} & $\pi_0$~\cite{pi0} & RDT~\cite{rdt1b} & DP3~\cite{dp3} & \methodname{} & \makecell{w/ WM\\Infer.} & \makecell{w/o WM\\Distill} \\
\midrule
\cellcolor{shortcolor}Pick Diverse Bottles & 6 & 7 & 27 & 2 & 52 & 53 & 55 & 43 \\
\cellcolor{shortcolor}Place Mouse Pad & 0 & 0 & 7 & 1 & 4 & 33 & 33 & 10 \\
\cellcolor{shortcolor}Place Object Scale & 1 & 0 & 10 & 1 & 15 & 66 & 64 & 56 \\
\cellcolor{shortcolor}Place Object Stand & 22 & 1 & 36 & 15 & 60 & 84 & 85 & 70 \\
\cellcolor{medcolor}Open Laptop & 49 & 56 & 85 & 59 & 82 & 84 & 85 & 75 \\
\cellcolor{medcolor}Place Bread Basket & 14 & 6 & 17 & 10 & 26 & 80 & 78 & 71 \\
\cellcolor{medcolor}Place Object Basket & 15 & 15 & 16 & 33 & 65 & 82 & 85 & 71 \\
\cellcolor{longcolor}Handover Block & 10 & 42 & 45 & 45 & 70 & 52 & 53 & 41 \\
\cellcolor{longcolor}Place Cans Plasticbox & 40 & 16 & 34 & 6 & 48 & 95 & 93 & 65 \\
\cellcolor{longcolor}Stack Blocks Two & 7 & 25 & 42 & 21 & 24 & 84 & 84 & 69 \\
\midrule
\rowcolor{avgcolor}Average & 16.4 & 16.8 & 31.9 & 19.3 & 44.6 & 71.3 & 71.5 & 57.1 \\
\bottomrule
\end{tabularx}

\end{table*}

\subsection{Simulation Benchmarks}

We evaluate on three benchmarks: LIBERO~\cite{libero} (single-arm tabletop), LIBERO-Plus~\cite{libero_plus} (robustness under domain perturbations), and RoboTwin~2.0~\cite{robotwin2} (bimanual manipulation). We compare the full \methodname{} with two variants: \methodname{} w/ WM Infer., which retains the world model at inference to generate future video from the current observation for action prediction; and \methodname{} w/o WM Distill, which removes distillation entirely.

\begin{figure}[t]
\centering
\includegraphics[width=\linewidth,pagebox=cropbox]{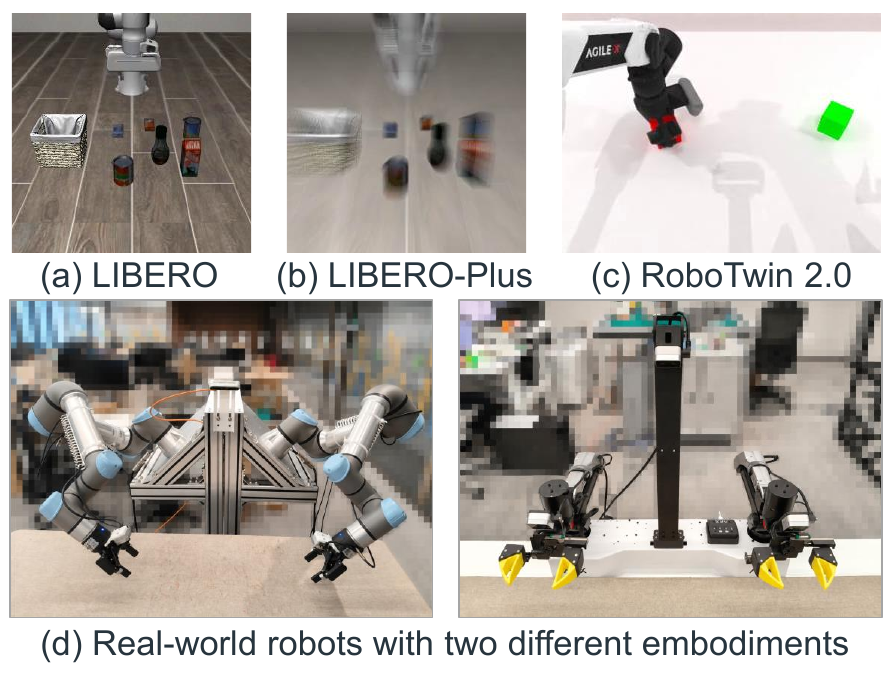}
\caption{\textbf{Evaluation benchmarks and robot platforms.} We evaluate \methodname{} on three simulation benchmarks---LIBERO, LIBERO-Plus, and RoboTwin~2.0---and on two real-world dual-arm embodiments used for physical manipulation experiments.}
\label{fig:exp_benchmark}
\end{figure}

\textbf{Benchmarks.}
\textit{LIBERO} comprises four suites (Spatial, Object, Goal, Long) with 10 tasks each evaluated over 50 episodes. \textit{LIBERO-Plus} extends LIBERO with perturbations along seven dimensions (Camera, Robot, Language, Light, Background, Noise, Layout); policies are trained on original LIBERO data without fine-tuning. \textit{RoboTwin~2.0} evaluates coordinated dual-arm control on 10 jointly trained tasks categorized by horizon length into short ($\leq$\,400), medium (400--800), and long ($\geq$\,800) steps. The benchmark suite and real-world platforms are summarized in Figure~\ref{fig:exp_benchmark}, and qualitative simulation rollouts are in Appendix~\ref{app:sim_rollout}.

\textbf{LIBERO.}
As shown in Table~\ref{tab:libero}, \methodname{} achieves the highest average success rate among prior baselines, surpassing OpenVLA-OFT~\cite{openvla,finetuning_vla} and $\pi_{0.5}$~\cite{pi05}. The improvement over \methodname{} w/o WM Distill validates that distilled structural priors contribute meaningful future-predictive information. Moreover, \methodname{} closely matches \methodname{} w/ WM Infer., confirming that our distillation preserves WAM-level performance without inference-time video generation.

\textbf{LIBERO-Plus.}
Table~\ref{tab:libero_plus} evaluates robustness under domain perturbations. Fast-WAM~\cite{fast_wam}, which uses video co-training but no explicit future generation at inference, obtains 15.9\% on Camera and 37.4\% on Noise. \methodname{} directly distills action-centric structural priors, achieving the highest average among baselines and surpassing OpenVLA-OFT by 9.1 points. \methodname{} is also comparable to or even outperforms \methodname{} w/ WM Infer., confirming that distilled priors preserve generalization benefits without video generation.

\textbf{RoboTwin~2.0.}
Table~\ref{tab:robotwin} shows \methodname{} achieves the highest average among baselines, outperforming DP3~\cite{dp3} by 26.7 points with advantages most pronounced on long-horizon tasks. \methodname{} remains on par with \methodname{} w/ WM Infer., confirming that the distilled priors largely preserve the world model's spatiotemporal reasoning capacity. The gap to \methodname{} w/o WM Distill further shows that distillation becomes increasingly important with task complexity.

\subsection{Real-World Experiments}

\textbf{Experiment setup.}
We deploy \methodname{} on two real robot platforms: a dual-arm UR5e system and a dual-arm ARX ACONE system, each equipped with three RGB cameras (one head-mounted and two wrist-mounted). The hardware embodiments and camera layouts are detailed in Figure~\ref{fig:exp_robot} in Appendix~\ref{app:real_setup}. We design six manipulation tasks spanning rigid-object insertion, deformable-object folding, and multi-step sequential manipulation: \textit{Insert the Drill}, \textit{Hang the Towel on the Hanger}, \textit{Place the Chain into the Box and Close the Box}, \textit{Fold the Cloth}, \textit{Fold the Towel}, and \textit{Stack the Blocks}; their initial and goal configurations are shown in Figure~\ref{fig:exp_task} in Appendix~\ref{app:real_setup}. For each task, we collect 300 teleoperated demonstrations for training. We compare against two baselines: GR00T N1.5~\cite{groot_n1}, a powerful VLA foundation model pretrained on large-scale cross-embodiment data, and Video Prediction Policy (VPP)~\cite{video_pred_policy}, a lightweight yet effective world-action model that also leverages pretraining. All methods are trained on the same 300 demonstrations per task.

\begin{inlinetable}
\caption{\textbf{Real-world comparison.} Each method uses 300 training demonstrations per task and is evaluated over 20 trials. Best in \textbf{bold}.}
\label{tab:real_comp}
\centering\fontsize{9}{10.5}\selectfont
\setlength{\tabcolsep}{3pt}
\begin{tabularx}{\linewidth}{l>{\centering\arraybackslash}p{55pt}*{2}{>{\centering\arraybackslash}X}}
\toprule
Task & GR00T N1.5 & VPP & \methodname{} \\
\midrule
Insert Drill           & 10/20 & 6/20 & \textbf{11}/20 \\
Hang Towel             & 13/20 & 8/20 & \textbf{15}/20 \\
Chain \& Close Box     & \textbf{16}/20 & 10/20 & \textbf{16}/20 \\
Fold Cloth             & \textbf{14}/20 & 7/20 & 13/20 \\
Fold Towel             & 11/20 & 5/20 & \textbf{14}/20 \\
Stack Blocks           & \textbf{18}/20 & 15/20 & \textbf{18}/20 \\
\midrule
\rowcolor{avgcolor}Avg.\ Success (\%) & 68.3 & 42.5 & \textbf{72.5} \\
\bottomrule
\end{tabularx}
\end{inlinetable}
\textbf{Comparison with baselines.}
As shown in Table~\ref{tab:real_comp}, each task is evaluated over 20 trials. \methodname{} achieves the highest average success rate (72.5\%), outperforming GR00T N1.5 (68.3\%) and VPP (42.5\%). GR00T N1.5 is competitive on individual tasks but lacks explicit future-predictive reasoning; VPP, despite its pretrained world model, does not disentangle dynamics from appearance, limiting effectiveness on visually complex manipulation. These results confirm that distilled structural priors transfer effectively to real-world settings.

\begin{inlinetable}
\caption{\textbf{Real-world ablation} on \textit{Stack the Blocks} (300 demos, 20 trials at extreme positions).}
\label{tab:real_ablation}
\centering\fontsize{9}{10.5}\selectfont
\setlength{\tabcolsep}{4pt}
\begin{tabularx}{\linewidth}{*{3}{>{\centering\arraybackslash}X}}
\toprule
\makecell{w/o WM\\Distill} & \makecell{w/o Disentangle} & \methodname{} \\
\midrule
8/20 & 15/20 & \textbf{18}/20 \\
\bottomrule
\end{tabularx}
\end{inlinetable}
\textbf{Real-world ablation.}
Table~\ref{tab:real_ablation} ablates on the \textit{Stack the Blocks} task, where all variants are trained on the same 300 demonstrations and blocks are deliberately placed at extreme positions to stress-test robustness. The results show a clear progression: the pure action model (w/o WM Distill) achieves only 8/20, adding entangled world model distillation (w/o Disentangle) improves to 15/20, and the full \methodname{} with disentangled distillation reaches 18/20, confirming that both world model distillation and dynamics-appearance disentanglement are essential for robust real-world performance under spatially challenging conditions. Representative successful and failed real-world rollouts are provided in Appendix~\ref{app:real_qualitative}; see Figures~\ref{fig:real_success_case} and~\ref{fig:real_failure_case}.

\subsection{Analysis}
\nopagebreak[4]

\subsubsection{Ablation Studies}

We ablate components of \methodname{} on RoboTwin~2.0, as shown in Figure~\ref{fig:ablation}, reporting success rates across horizon categories.

\begin{inlinefigure}
\centering
\includegraphics[width=\linewidth]{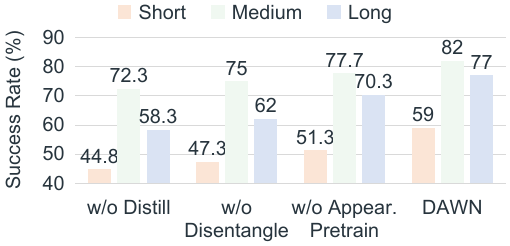}
\caption{\textbf{Ablation study on RoboTwin~2.0.} Success rates (\%) across task horizon categories for four model variants.}
\label{fig:ablation}
\end{inlinefigure}

\textbf{Effect of dynamics-appearance disentanglement.}
Adding the appearance pathway (trained from scratch) yields gains over entangled distillation, especially on long-horizon tasks, supporting the role of a dedicated appearance branch in encouraging the action branch to specialize in dynamics through complementary learning.

\textbf{Effect of appearance pathway pretraining.}
Initializing with pretrained InstructPix2Pix weights achieves the strongest performance, as pretrained visual generation priors enable more effective appearance absorption from early training, amplifying disentanglement.

\subsubsection{Inference Efficiency}

Table~\ref{tab:efficiency} compares inference latency on a single NVIDIA RTX 4090, averaged over 10 runs. \methodname{} runs at 79.6\,ms per step, 1.9$\times$ faster than \methodname{} w/ WM Infer.\ at 148.5\,ms and 5.6$\times$ faster than Fast-WAM~\cite{fast_wam} at 442.0\,ms, which still routes observations through the full video DiT backbone as a single-pass encoder. Combined with the competitive task performance in Tables~\ref{tab:libero}--\ref{tab:robotwin}, the results confirm that discarding the world model at inference effectively eliminates generative overhead while preserving the benefits of world model distillation.

\begin{inlinetable}
\caption{\textbf{Inference efficiency.} Avg.\ inference time (ms) per step on a single RTX 4090.}
\label{tab:efficiency}
\centering\fontsize{9}{10.5}\selectfont
\setlength{\tabcolsep}{4pt}
\begin{tabularx}{\linewidth}{Xc}
\toprule
Method & Time (ms) $\downarrow$ \\
\midrule
Fast-WAM~\cite{fast_wam} & 442.0 \\
\methodname{} w/ WM Infer. & 148.5 \\
\methodname{} & \textbf{79.6} \\
\bottomrule
\end{tabularx}
\end{inlinetable}
\section{Conclusion}

We present a training-inference asymmetric framework that bridges the gap between WAM effectiveness and real-time deployment efficiency. By distilling action-centric structural priors from a frozen world model through dynamics-appearance disentangled distillation, our approach transfers future-predictive advantages into compact action representations without requiring the world model at inference. Complementary learning with an auxiliary appearance generator encourages the distilled representations to focus on action-relevant dynamics rather than visual appearance, enabling video-free deployment that matches WAM-level performance while maintaining standard VLA inference efficiency, and offering a practical path toward deploying world-model-informed policies in real-time closed-loop control.

\textbf{Limitations and future work.}
The distilled representations depend on the coverage and quality of the frozen world model; richer contact dynamics, deformable-object interactions, and highly novel scenes may benefit from stronger teachers or additional sensory supervision. Future work could extend this framework with uncertainty-aware distillation, tactile feedback, and continual closed-loop refinement, enabling the action model to adapt through real physical interaction.

\clearpage
\appendices

\startcontents[appendix]
\noindent\textbf{\large Appendix Table of Contents}
\vspace{0.3em}
\printcontents[appendix]{}{1}{\setcounter{tocdepth}{2}}
\vspace{1em}

\section{Related Work}
\label{app:related_work}

\subsection{Vision-Language-Action Models}

The remarkable generalization achieved by large-scale vision-language pretraining has motivated researchers to repurpose such multimodal backbones for robotic control, giving rise to the Vision-Language-Action (VLA) paradigm---end-to-end models that map raw visual observations and language instructions directly to motor commands. RT-2~\cite{rt2} pioneered this direction by demonstrating that a pretrained vision-language model can be fine-tuned to output tokenized robot actions, thereby transferring web-scale knowledge to manipulation tasks. This insight was rapidly amplified by open-source generalist policies such as OpenVLA~\cite{openvla} and Octo~\cite{octo}, which leveraged large cross-embodiment datasets~\cite{rtx,droid,agibot}, and by the $\pi_0$ family~\cite{pi0,pi05,pi06} that progressively scaled flow-matching VLAs toward open-world generalization and continual learning from online experience. In parallel, industrial foundation models~\cite{dm0,xiaomi0,groot_n1,abotm0,qwen_robotmanip_2026,xiaomi_robotics_1_2026} and multimodal agent architectures~\cite{magma,chatvla,chatvla2} have driven the paradigm toward real-time deployment and unified perception--action capabilities, supported by a growing ecosystem of open designs~\cite{vlm4vla,unified_vla_model,vla0,openhelix,realmirror,nora,xr1,rdt1b,bagelvla,otter} evaluated on standardized benchmarks~\cite{calvin,libero,libero_plus,libero_x,simpler,libero_safety_2026,sc3_eval_2026}.

A central design question in VLAs is how to represent continuous robot actions within a discrete language-model backbone. One strand of research develops compact discrete tokenizers---via DCT-based compression~\cite{fast_tokenizer,faster_tokenizer,faster_flow}, vector quantization~\cite{vqvla}, or universal latent action distillation~\cite{latbot,motion_focused_latent_action_2026}---that enable autoregressive generation of multi-step action chunks. A complementary strand replaces discrete decoding entirely with continuous diffusion or flow-matching action heads~\cite{dtp,diffusion_vla,flower,lladavla,discrete_diff_vla,unified_diff_vla,digflow}, allowing multimodal action distributions to be captured without discretization artifacts. Hybrid architectures that combine autoregressive reasoning with diffusion-based action generation~\cite{hybridvla,dvla} further suggest that the two paradigms offer complementary strengths, and the optimal design trade-off remains an open question.

Reactive, single-step policies frequently struggle with compositional or long-horizon manipulation, motivating the integration of explicit or latent reasoning into VLAs. Explicit chain-of-thought methods produce visual or linguistic rationales prior to acting~\cite{cotvla,acotvla,dualcotvla,halo,manualvla,vlaser,agenticrobot}, whereas latent reasoning approaches encode deliberation into hidden representations for faster inference~\cite{thinkact,fast_thinkact,latent_reasoning_vla,last0,onetwovla,vlar1,dualvla,think_less_act_early_2026}. Orthogonally, monocular VLAs often misjudge depth and contact geometry, prompting the integration of point clouds, stereo cues, and explicit 3D representations~\cite{dp3,spatialvla,pointvla,geovla,cavla3d,activevla,cvla,stereovla,geopredict,bridgevla,grounding_camera,lamp,spatial_forcing,spatial_aware_vla,three_d_generalist,lawm3d_2026,foveated_perception_2026}. Because both reasoning and 3D perception incur additional computational cost, a parallel thread investigates making VLAs lightweight enough for real-time control through layer skipping, token pruning, early-exit decoding, and knowledge distillation~\cite{molevla,swiftvla,starvla,think_twice,cogvla,vitavla,ceedvla,etts_2026,skelewam_2026,rho_vla_2026,jetson_pi_2026}.

Beyond core architecture design, extending VLA capabilities along multiple axes has attracted broad attention. On the input side, force/torque and tactile sensors supply contact-rich feedback that vision alone cannot capture~\cite{forcevla,vlatouch,tavla}, while recurrent and reconstructive memory mechanisms enable history-aware perception over extended manipulation sequences~\cite{memoryvla,rememvla,contextvla,reconvla,mem_world_2026}. On the data side, learning from large-scale egocentric and third-person human videos bridges the embodiment gap between web-sourced data and robot demonstrations~\cite{egovla,beingh0,emergence_h2r,scalable_vla_human,motion_focused_latent_action_2026}. On the embodiment side, cross-platform transfer~\cite{xvla,metavla,xeworld_2026} and morphology-specific architectures for whole-body locomotion~\cite{wholebodyvla}, mobile manipulation~\cite{momanipvla}, bimanual coordination~\cite{twinvla}, and dexterous hands~\cite{dexora,e2e_dexterous} extend VLAs well beyond single-arm table-top settings. Task-level generalization has been pursued through visual prompting interfaces~\cite{vpvla,crayonrobo,controlvla}, handling of dynamic objects and task switching~\cite{dynamicvla,graspvla,switchvla}, richer instruction following~\cite{instructvla,seeing_to_act,unveiling_vla}, and hierarchical planning for long-horizon goals~\cite{hivla,lohovla,anticipation_vla,remac,tau0_vla_2026,ghost_2026,roboharness_2026}.

Although imitation learning dominates VLA training, its performance ceiling is bounded by the quality and coverage of demonstrations. Reinforcement learning offers a principled route to surpass this ceiling through reward-verified fine-tuning in simulation~\cite{vlar_ft,self_improving_vla,evolve_vla,world4rl_2026,self_improving_world_policy_2026,flowdpg_2026}, test-time verification and best-of-$N$ sampling~\cite{scaling_verification,robomonkey,safe_vla,fpcvla,wise_vla_2026}, and systematic empirical studies that characterize when and how RL enhances VLA generalization~\cite{what_can_rl,finetuning_vla,exploring_limits,from_intention,breaking_lockin,performant_real_rl_manip_2026,diversified_experience_vla_2026}. Complementary adaptation strategies that steer pretrained VLAs toward novel scenarios without full retraining have also shown promise~\cite{alignthensteer,antigrounding,vla2,foca_2026}.

Most relevant to our work, a growing body of VLA methods enriches the action policy with a predictive world model. These approaches learn next-state or next-frame predictions as auxiliary objectives~\cite{vlajepa,upvla,dual_stream_diff,starry,trivla,dreamvla,a2world_2026,vipsim_2026,dvg_wm_2026}, close the loop between world-model imagination and policy improvement~\cite{world_vla_loop,towards_practical_wm,wm_dagger,gigabrain,causal_wm_robot_2026,self_improving_world_policy_2026}, or decouple intent prediction from action execution~\cite{dial,eva_vla}. Recent diagnostics also test whether action-conditioned world models faithfully follow the supplied actions~\cite{action_following_world_models_2026}. While these methods demonstrate that world knowledge benefits action prediction, they typically \emph{jointly} train the predictive and control components, coupling their representational capacity and optimization dynamics. In contrast, our framework first trains a world model in isolation to master state-transition dynamics, then distills the learned representations into a lightweight action policy---allowing each module to specialize without mutual interference.

\subsection{World Action Models}

The finding that video generation models trained on internet-scale data implicitly capture physical dynamics has spurred a family of methods that employ video prediction as a planning substrate. A recent survey organizes this expanding world-action-model design space~\cite{world_action_survey_2026}. Pioneering work demonstrated that text-conditioned video synthesis can serve as a universal policy planner~\cite{unipi,video_lang_plan}, and subsequent methods extracted control signals from actionless video via dense correspondences~\cite{learn_act_dense} or leveraged generated human-hand videos to guide robot execution~\cite{gen2act,imitating_generated}. Scaling this idea, large video foundation models have been pretrained on web-scale data and then adapted for manipulation~\cite{unleashing_video,gr2,grmg,videovla,cosmos_policy,paiworld_2026,embodiedvae_2026}, with extensions to long-horizon video generation~\cite{roboenvision,vipsim_2026}, task-relevant attention specialization~\cite{guidedvla}, and multi-modal video--action co-generation~\cite{covar,mimic_video}.

A key limitation of cascaded video-then-action pipelines is that errors in the predicted video compound before reaching the action decoder. Joint world-action models (WAMs) address this by simultaneously denoising or generating video and actions within a shared architecture, enabling bidirectional information flow between predictive and control representations~\cite{pred_action,unified_vam,unified_wm,f1_model,dit4dit,uniwam_2026,dswam_2026,geniworld_2026,magic_w0_2026}. This paradigm has been extended to unified autoregressive formulations~\cite{rynnvla,worldvla,jepa_wam_2026,flex_pi_2026}, action-centered architectures~\cite{gigaworld_policy,ati_vla_2026}, implicit value-based planning~\cite{world_value_action,tau0_vla_2026,world_value_models_2026}, future representation alignment~\cite{frappe,flare,vjepa_policy_2026}, and multi-modal world modeling that incorporates tactile feedback~\cite{omnivta}. Recent results explore zero-shot policies and cross-embodiment transfer~\cite{wam_zeroshot,pi07}, while predictive visual representations can support generalist control~\cite{video_pred_policy}.

Operating in pixel space, however, is computationally expensive and entangles visual appearance with the underlying dynamics. Latent action pretraining~\cite{lapa,token_world_2026,lawm3d_2026} addresses this by learning a compact action space from unlabeled video, enabling large-scale VLA training without paired action labels. This principle has been extended to adaptable latent world models~\cite{adaworld,motus,villax,xeworld_2026}, billion-parameter latent dynamics modules~\cite{lda1b}, and skill-compositional post-training~\cite{world2act,dexworldmodel,act2goal,robointer15_2026,continual_wam_replays_2026}. Concurrently, 4D spatiotemporal world models~\cite{tesseract,geo4d_video,unified4d_wam} capture geometric evolution over time. A growing line of work also addresses computational and deployment challenges: some investigate whether test-time imagination is always necessary or can be bypassed via distilled shortcuts~\cite{fast_wam,noisegate,when_trust_imagination,svam,rift_wam_2026,wise_vla_2026,etts_2026,faster_wam_2026}, others explore online adaptation to changing conditions~\cite{harmowam,adaworldpolicy,foca_2026}, and recent efforts enrich WAM representations through object-level structure~\cite{oawam,skelewam_2026}, intent-aware spatial value maps~\cite{aim_wam,activewam_2026}, parameter-efficient cross-model knowledge transfer~\cite{cktwam}, and system-level integration of multiple predictive components~\cite{motubrain,selfwam_2026}. ActiveWAM further couples observation selection with world-action modeling~\cite{activewam_2026}.

Recent surveys summarize the broader language-conditioned manipulation and world-model landscape~\cite{bridging_language_action_survey_2026,world_models_robot_manip_survey_2026}. Despite the rapid progress in both VLA and WAM communities, many approaches couple world modeling and action generation through shared representation learning or inference-time world-model computation. Our work challenges this premise. By first training a world model to learn rich, transferable state-transition dynamics and then distilling this knowledge into a dedicated action policy, we allow each module to specialize in its own objective, yielding a decoupled framework that combines the predictive power of world models with the deployment efficiency of lightweight VLA policies.

\section{World Model Details}
\label{app:world_model}

\subsection{Architecture}
The backbone is built on LTX-Video~\cite{ltxvideo}, a 2B-parameter Diffusion Transformer (DiT) pretrained for video generation. In our implementation, the video VAE provides 16$\times$ spatial downsampling and 8$\times$ temporal downsampling, substantially reducing the token count for efficient training and inference. Given a language instruction and the current multi-view observation, the backbone predicts a future clip at 256$\times$256 resolution over a horizon of $K{=}24$ frames using a flow-matching objective in the VAE latent space.

\subsection{Training Data and Configuration}
\label{subsec:training_data_config}

The video diffusion backbone is adapted on a mixture of robot manipulation videos and egocentric human activity data:
\begin{itemize}
    \item \textit{Robot videos}: Open X-Embodiment~\cite{rtx}, AgiBotWorld~\cite{agibot}, Galaxea~\cite{galaxea}, RoboMIND~\cite{robomind}, and RoboCOIN~\cite{robocoin}, collectively spanning single-arm and bimanual platforms with diverse end-effectors, camera viewpoints, and task categories.
    \item \textit{Human videos}: Ego4D~\cite{ego4d} and Humanoid Everyday~\cite{humanoid_everyday}, providing rich egocentric interaction patterns including object manipulation, tool use, and dexterous hand activities.
\end{itemize}
The combined video corpus covers a broad spectrum of embodiments, interaction dynamics, and visual environments, enabling the backbone to internalize generalizable spatiotemporal priors. During \methodname{} training, the video backbone is kept entirely frozen. The Qwen3-VL backbone, the MLP action head, and the distillation module are jointly optimized, while the frozen teacher provides stable spatiotemporal targets.

For downstream evaluation, the action model is fine-tuned on benchmark-specific demonstration data: LIBERO training demonstrations for both LIBERO and LIBERO-Plus evaluation, and the RoboTwin~2.0 clean-setting demonstrations for RoboTwin~2.0 evaluation.

\section{\methodname{} Architecture and Training Details}
\label{app:training}

\subsection{Model Architecture}

Table~\ref{tab:arch} summarizes the architecture of each component in \methodname{}. The configuration shown corresponds to the RoboTwin~2.0 training setup.

\begin{table}[htbp]
\centering
\caption{\textbf{Model architecture overview.}}
\label{tab:arch}
\fontsize{9}{10.5}\selectfont
\setlength{\tabcolsep}{3pt}
\begin{tabularx}{\columnwidth}{@{}l>{\raggedright\arraybackslash}Xr@{}}
\toprule
Component & Specification & Parameters \\
\midrule
VLM backbone & Qwen3-VL-4B-Instruct & 4B \\
\quad Hidden dimension & 2048 & --- \\
\quad Observation resolution & 224$\times$224 & --- \\
Action head & MLP & --- \\
\quad Hidden size & 1024 & --- \\
\quad Action chunk length & 50 & --- \\
\quad Action dimension & 14 & --- \\
\midrule
World model backbone & LTX-Video DiT (frozen) & 2B \\
\quad Num layers & 28 & --- \\
\quad Input resolution & 256$\times$256 & --- \\
\quad Future horizon & 24 frames & --- \\
\midrule
Appearance pathway & InstructPix2Pix + LoRA & 1B \\
\midrule
Feature decoder & Conv2d + GroupNorm + Conv2d & --- \\
\bottomrule
\end{tabularx}
\end{table}

\subsection{Training Hyperparameters}

Table~\ref{tab:hyper} lists the training hyperparameters used for \methodname{} on the RoboTwin~2.0 benchmark.

\begin{table}[htbp]
\centering
\caption{\textbf{Training hyperparameters.}}
\label{tab:hyper}
\fontsize{9}{10.5}\selectfont
\setlength{\tabcolsep}{3pt}
\begin{tabularx}{\columnwidth}{@{}>{\raggedright\arraybackslash}Xl@{}}
\toprule
Hyperparameter & Value \\
\midrule
Optimizer & AdamW \\
Learning rate (VLM backbone) & $1 \times 10^{-5}$ \\
Learning rate (action head) & $1 \times 10^{-4}$ \\
Learning rate (appearance pathway) & $5 \times 10^{-6}$ \\
LR scheduler & Cosine (min LR $5 \times 10^{-7}$) \\
Warmup steps & 5,000 \\
Batch size (per device) & 16 \\
Gradient accumulation steps & 6 \\
Distributed strategy & DeepSpeed ZeRO-2 \\
GPUs & 2$\times$ NVIDIA H200 \\
\bottomrule
\end{tabularx}
\end{table}

\section{Real-World Experimental Setup}
\label{app:real_setup}

\begin{figure}[ht]
\centering
\includegraphics[width=\linewidth,pagebox=cropbox]{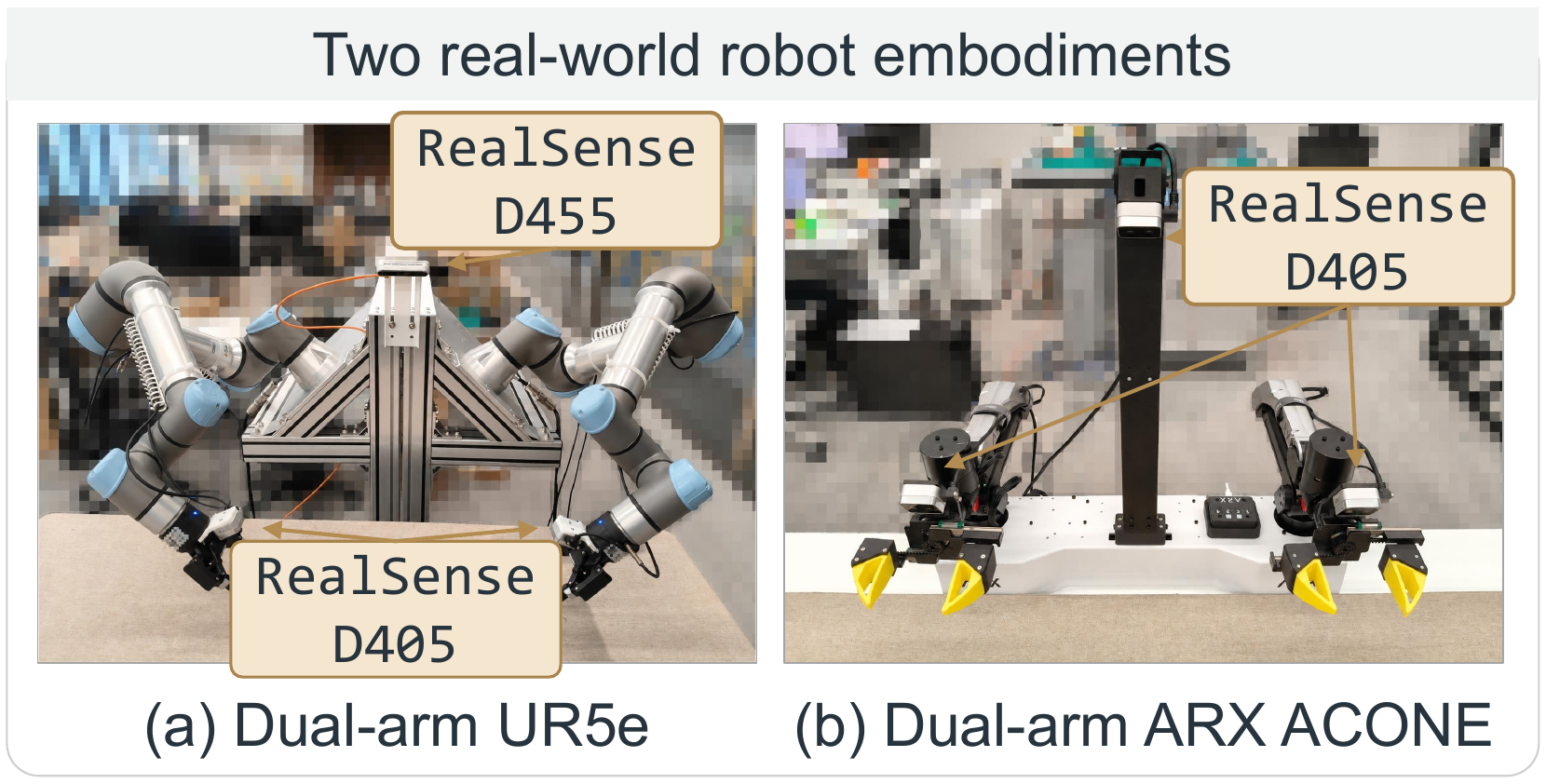}
\caption{\textbf{Real-world robot embodiments.} Left: the dual-arm UR5e setup with a head-mounted RealSense D455 and wrist-mounted RealSense D405 cameras. Right: the dual-arm ARX ACONE setup with the same multi-view camera configuration.}
\label{fig:exp_robot}
\end{figure}

\begin{figure}[p]
\centering
\includegraphics[width=\linewidth,height=0.86\textheight,keepaspectratio,pagebox=cropbox]{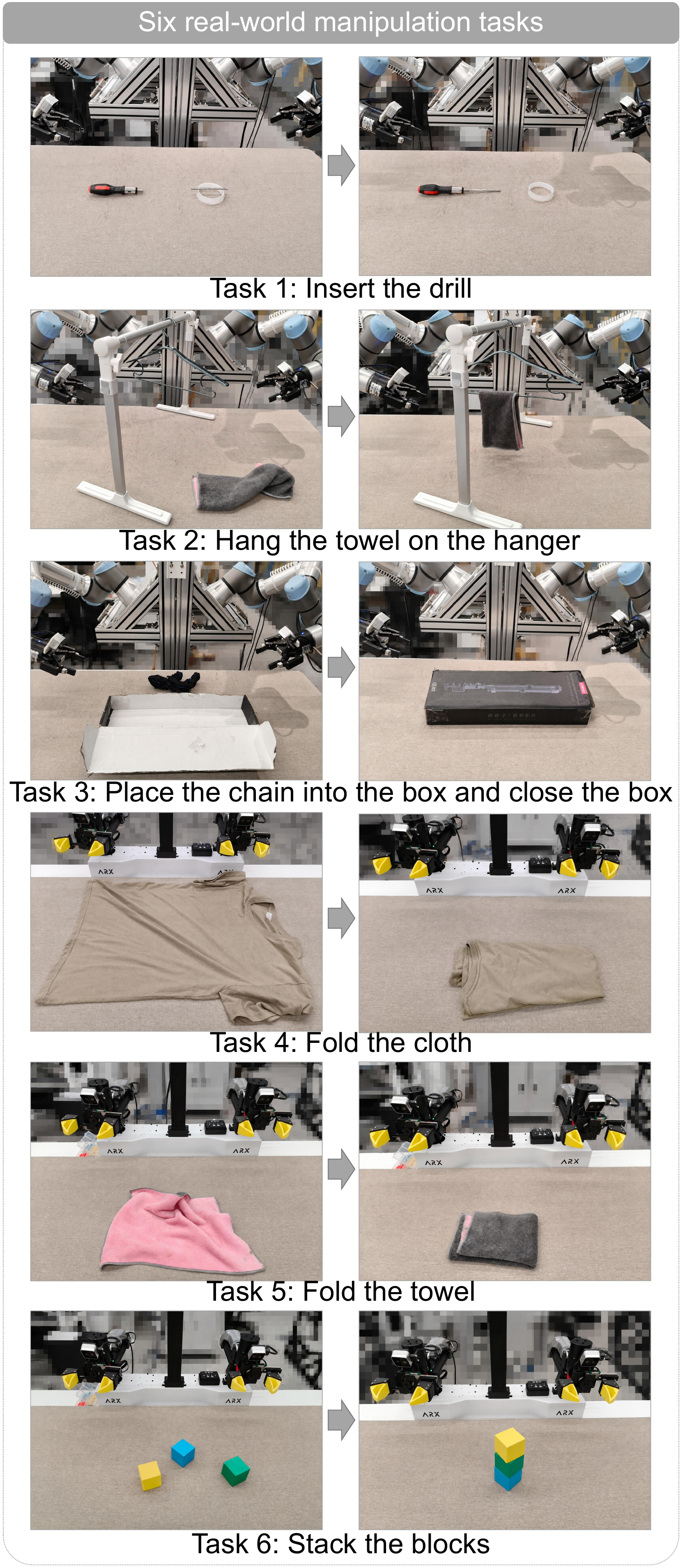}
\caption{\textbf{Real-world manipulation tasks.} Initial and goal configurations for six tasks: Insert the Drill, Hang the Towel on the Hanger, Place the Chain into the Box and Close the Box, Fold the Cloth, Fold the Towel, and Stack the Blocks.}
\label{fig:exp_task}
\end{figure}

Figure~\ref{fig:exp_robot} shows the two real-world robot embodiments used in our physical experiments, including the head-mounted and wrist-mounted RGB camera views. Figure~\ref{fig:exp_task} summarizes the initial and goal configurations for the six manipulation tasks evaluated in the real world.

\section{Qualitative Visualization}
\label{app:qualitative}

\subsection{Simulation Rollout Visualization}
\label{app:sim_rollout}

\begin{figure*}[t]
\centering
\includegraphics[width=\linewidth]{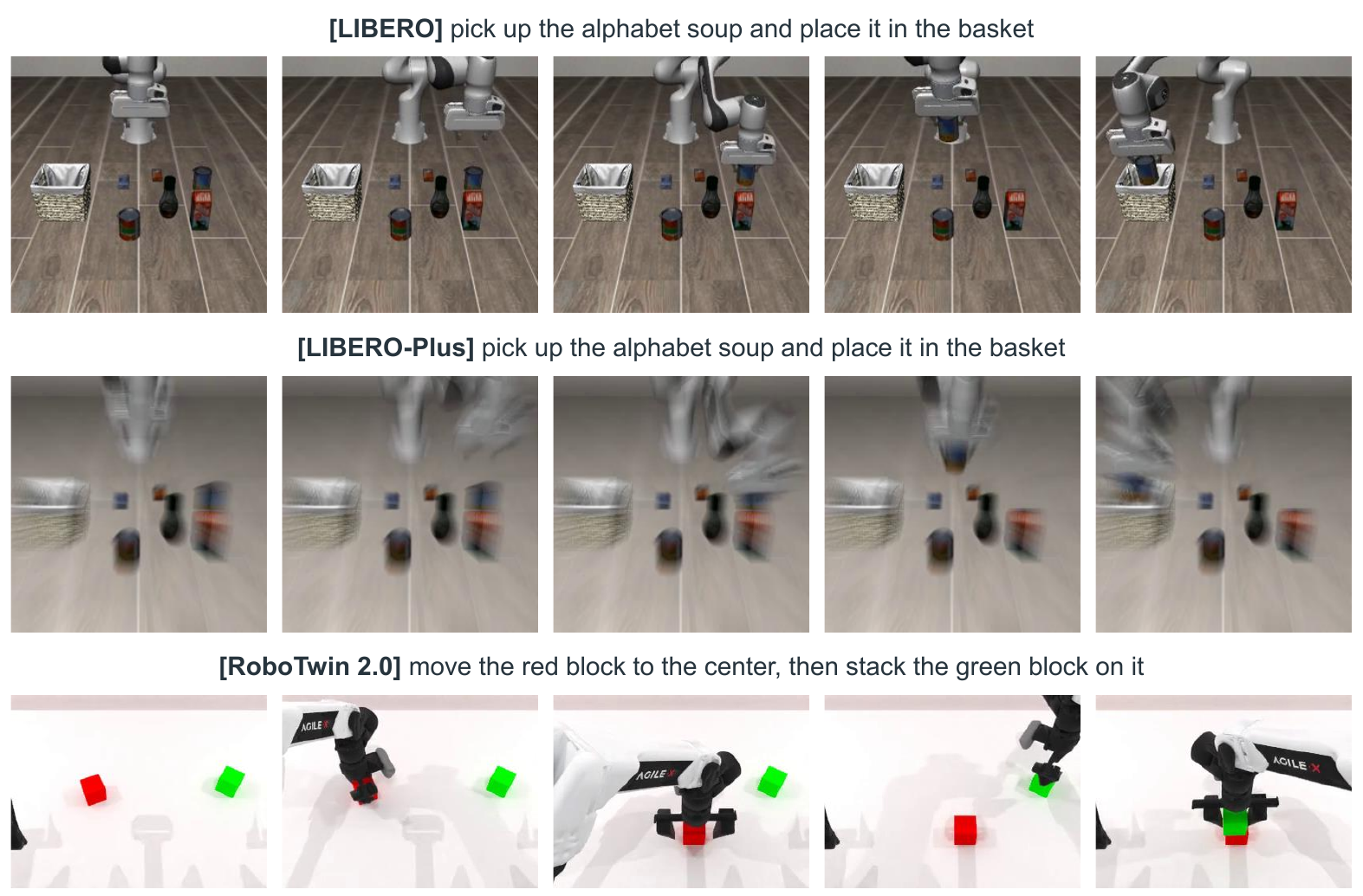}
\caption{\textbf{Qualitative visualization of successful rollouts on three benchmarks.} Each row shows keyframe sequences from representative tasks in LIBERO, LIBERO-Plus, and RoboTwin~2.0, demonstrating the diverse manipulation capabilities of \methodname{}.}
\label{fig:success_case}
\end{figure*}

\begin{figure*}[t]
\centering
\includegraphics[width=\linewidth,pagebox=cropbox]{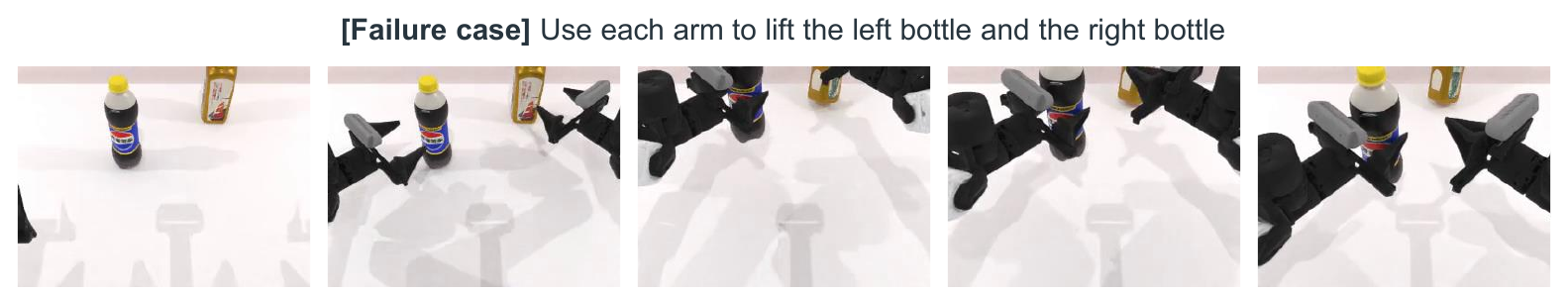}
\caption{\textbf{Representative simulation failure case on RoboTwin~2.0.} A bimanual task in which the policy fails to coordinate simultaneous dual-arm grasping.}
\label{fig:sim_failure_case}
\end{figure*}

Figure~\ref{fig:success_case} presents representative successful rollouts of \methodname{} across all three simulation benchmarks: LIBERO, LIBERO-Plus, and RoboTwin~2.0. These qualitative examples illustrate the diversity of manipulation skills acquired by our policy, including precise spatial reasoning, robust generalization under domain perturbations, and coordinated bimanual control over varying task horizons. Figure~\ref{fig:sim_failure_case} shows a representative failure case on RoboTwin~2.0, where the policy fails to coordinate simultaneous dual-arm bottle grasping, highlighting a remaining challenge in synchronized bimanual control.

\subsection{Real-World Rollout Visualization}
\label{app:real_qualitative}

\begin{figure*}[p]
\centering
\includegraphics[width=0.95\linewidth,pagebox=cropbox]{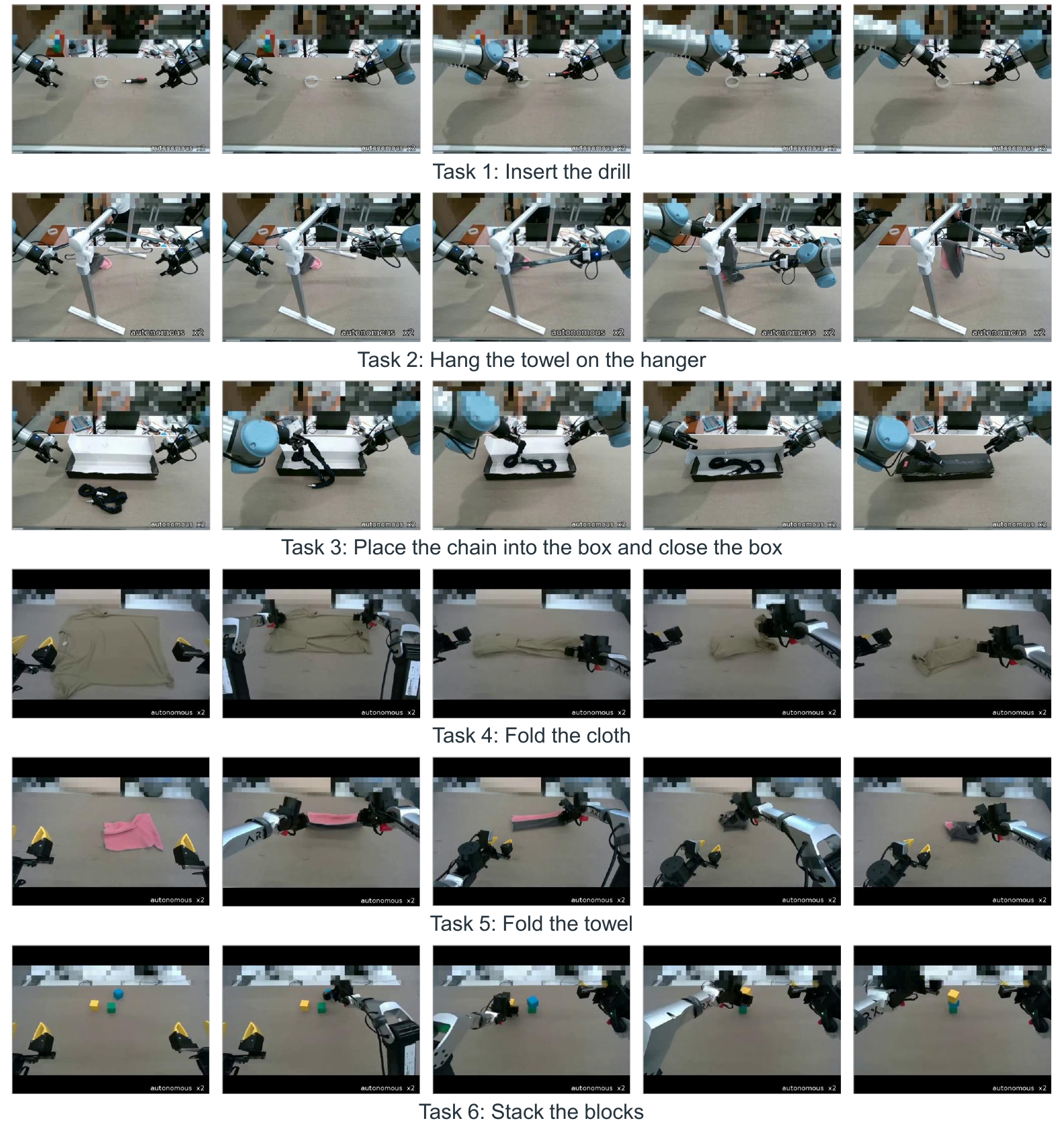}
\caption{\textbf{Representative successful real-world rollouts.} Keyframe sequences from six physical manipulation tasks demonstrate that \methodname{} transfers to insertion, hanging, box closing, deformable-object folding, and block stacking across the two real-world embodiments.}
\label{fig:real_success_case}
\end{figure*}

\begin{figure*}[t]
\centering
\includegraphics[width=\linewidth,pagebox=cropbox]{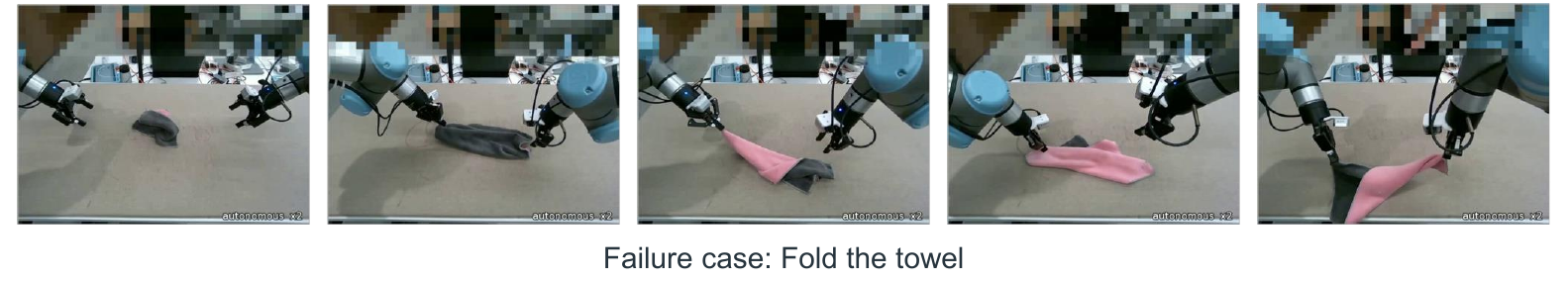}
\caption{\textbf{Representative real-world failure case.} A towel-folding rollout in which the policy grasps and moves the towel but does not complete the final fold, illustrating a remaining failure mode under deformable-object manipulation.}
\label{fig:real_failure_case}
\end{figure*}

Figure~\ref{fig:real_success_case} presents representative successful real-world rollouts across the six physical tasks. Figure~\ref{fig:real_failure_case} shows a representative failure case on towel folding, where the policy makes partial progress but does not complete the final fold.

\end{document}